\pdfoutput=1
\documentclass{article}

\usepackage[margin=1in]{geometry}
\usepackage[T1]{fontenc}
\usepackage[utf8]{inputenc}
\usepackage{microtype}
\usepackage{mathpazo}
\usepackage{amsmath,amssymb,amsthm,bm,mathtools}
\usepackage{booktabs,tabularx,array,multirow}
\usepackage{graphicx,xcolor,colortbl}
\usepackage[labelfont=bf]{caption}
\usepackage{tcolorbox}
\usepackage{algorithm,algpseudocode}
\usepackage{url}
\usepackage{natbib}
\usepackage{hyperref}

\definecolor{linkblue}{HTML}{0072B2}
\definecolor{oursgray}{gray}{0.92}
\newcommand{\cc}{\cellcolor{oursgray}}
\hypersetup{colorlinks=true,citecolor=linkblue,linkcolor=linkblue,urlcolor=linkblue}

\makeatletter
\renewcommand{\paragraph}{%
  \@startsection{paragraph}{4}%
  {\z@}{1.5ex \@plus 1ex \@minus .2ex}{-1em}%
  {\normalfont\normalsize\bfseries}%
}
\makeatother

\newtcolorbox{takeawaybox}[1]{%
  colback=linkblue!4,
  colframe=linkblue!70!black,
  boxrule=0.6pt,
  arc=2pt,
  left=7pt,
  right=7pt,
  top=4pt,
  bottom=4pt,
  toptitle=2pt,
  bottomtitle=2pt,
  before skip=6pt,
  after skip=6pt,
  fonttitle=\bfseries\small,
  fontupper=\small,
  title={#1}
}

\newcommand{\E}{\mathbb{E}}
\newcommand{\KL}{\mathrm{KL}}
\newcommand{\ind}{\mathbf{1}}
\newcommand{\calD}{\mathcal{D}}
\newcommand{\calE}{\mathcal{E}}
\newcommand{\calB}{\mathcal{B}}

\newcommand{\fix}{\mathrm{fix}}

\title{What to Measure When Allocating Precision in MoE Models}

\author{
  Tianyun Yang$^{1}$,\ \, Congliang Chen$^{2,1}$,\ \, Tian Ding$^{1,3,2}$,\ \, Ruoyu Sun$^{4,1,2}$\\[5pt]
  {\normalsize $^{1}$SICIAM, Shenzhen Research Institute of Big Data \quad $^{2}$Shenzhen Loop Area Institute}\\
  {\normalsize $^{3}$AutoKernel \quad $^{4}$The Chinese University of Hong Kong, Shenzhen}\\[3pt]
  {\small\texttt{tianyunyoung@hotmail.com}}
}
\date{}

\begin{document}

\maketitle

\begin{abstract}
Mixed-precision quantization reduces memory in mixture-of-experts (MoE) models, but directly evaluating every precision assignment is intractable. Existing methods therefore sum single-module output distortions to score an allocation. While this additive scoring accurately ranks allocations in dense models, it can fail in MoE models---even when each expert's distortion is measured exactly under standard routing. Surprisingly, freezing the original routing during single-expert measurement predicts joint distortion far better.
To understand why and determine what signal should guide allocation, we introduce an analytical framework for MoE quantization distortion. Specifically, we decompose joint distortion exactly into \emph{fixed-route distortion} along the original routing path and a signed \emph{routing residual} from changes in expert selection. This decomposition reveals two findings. First, routing residuals of individual experts exhibit strong negative interactions and largely cancel among experts, so including them in an additive score can degrade allocation rankings. Second, at low precision, the fixed-route component dominates joint distortion and closely preserves its ranking across allocations, making it a reliable scoring target.
Building on these findings, we design a two-stage allocator: it first initializes allocations by minimizing summed single-expert fixed-route sensitivities (efficiently approximated via Fisher information), and then jointly refines them to correct remaining interactions and approximation errors. Across Qwen3-30B-A3B, Qwen3.5-35B-A3B, and GPT-OSS-20B, our method quantizes experts to 2 bits on average with a mean accuracy drop under 3 percentage points. On Qwen3-30B-A3B, H100 serving reaches $2.47\times$ FP16 ($1.56\times$ FP8) throughput and cuts FP16 memory by $79.7\%$.
\end{abstract}

\section{Introduction}

Mixture-of-experts (MoE) architectures increase the parameter capacity of large language models (LLMs) while activating only a subset of experts for each token~\citep{fedus2022switch}. Quantizing expert weights substantially reduces memory requirements and, with efficient low-bit kernels, accelerates inference. Because experts differ in quantization sensitivity~\citep{duanmu2025mxmoe,deng2026gemq}, assigning heterogeneous bit widths across experts can trade model quality for memory more favorably than uniform precision. While mixed-precision methods can capture cross-module interactions via joint search or game-theoretic modeling in smaller, layer-wise search spaces~\citep{wang2019haq,sieberling2025evopress,zhao2025coopq}, expert-wise allocation in MoE models spans thousands of routed experts (even with two precisions, $N$ experts admit $2^N$ combinations), making direct joint search intractable. Existing expert-wise MoE allocation methods therefore fall back to additive scores that sum single-expert sensitivities~\citep{dong2020hawqv2,huang2024pmq,deng2026gemq}, obtained either by \emph{direct measurement}---quantizing one expert at a time and measuring output distortion~\citep{li2024quantmoe,modelopt2026autoquantize}---or by gradient-based approximations~\citep{dong2019hawq,li2023llmmq,kim2024squeezellm,deng2026gemq}.

\begin{figure}[!t]
\centering
\includegraphics[width=0.8\textwidth]{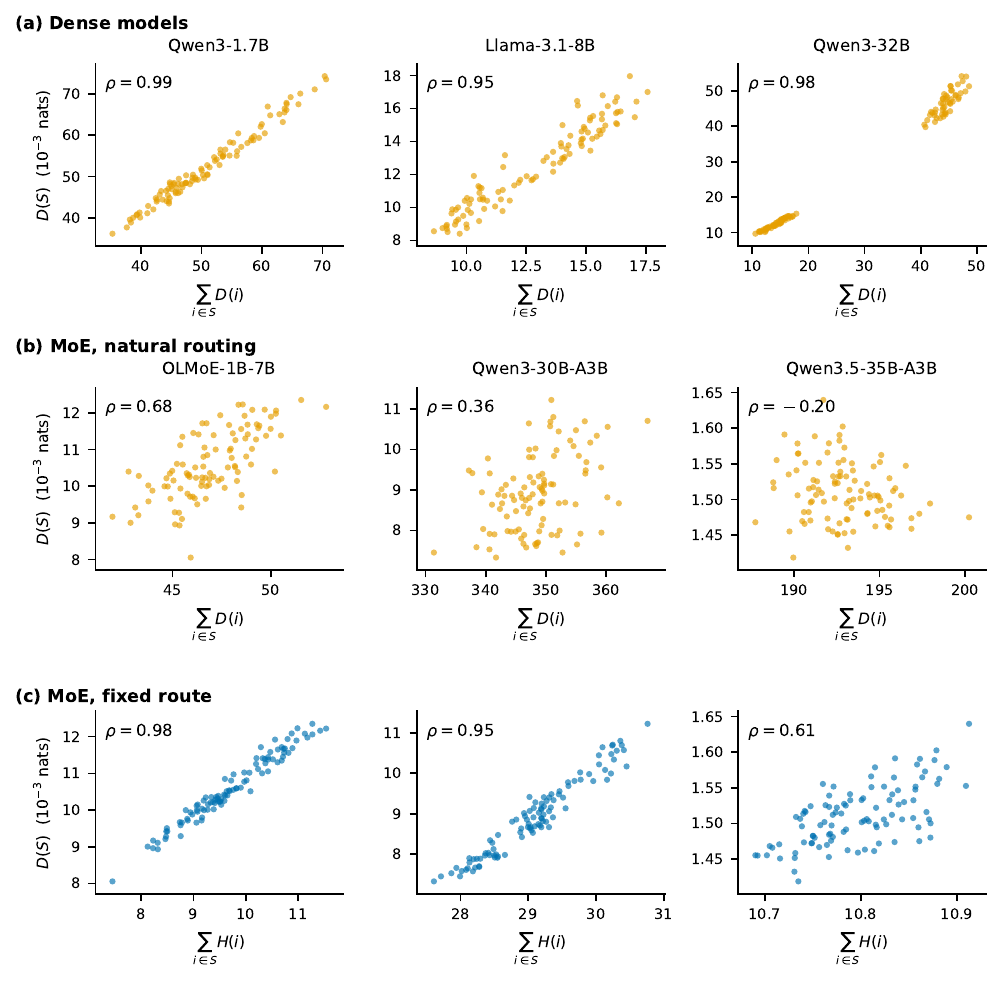}
\caption{Summed single-unit distortions against joint distortion $D(S)$, measured on $100$ random assignments that quantize half of the units at INT4 with group size $128$. All axes are in $10^{-3}$ nats, and each panel is annotated with its Spearman correlation $\rho$. While summed single-unit distortions closely track $D(S)$ in dense models~(a, $\rho \ge 0.95$), \emph{routing-aware} single-expert measurements (under standard routing) rank joint allocations poorly in MoE models~(b, $\rho$ down to $-0.20$). Freezing expert selections to the original model (\emph{routing-frozen}) substantially restores the ranking across all three models~(c, $\rho = 0.61\text{--}0.98$).}
\label{fig:rank-similarity}
\end{figure}

To test whether additive single-expert scoring reliably ranks joint precision assignments in MoE models, we compare summed single-unit distortions against measured joint distortion on mixed INT4/FP16 configurations. Under standard \emph{routing-aware} measurement---where expert selections change with quantization perturbations---additive scoring ranks joint MoE allocations poorly, with Spearman correlations of only $0.36$ on Qwen3-30B-A3B and $-0.20$ on Qwen3.5-35B-A3B (Figure~\ref{fig:rank-similarity}(b)). By contrast, on the dense models we test (Qwen3-1.7B, Llama-3.1-8B, and Qwen3-32B), summing directly measured single-module distortions ranks joint assignments accurately ($\rho \ge 0.95$; Figure~\ref{fig:rank-similarity}(a)). Surprisingly, repeating the MoE measurement in a \emph{routing-frozen} regime that holds expert selections fixed to the original model raises these correlations to $0.95$ and $0.61$ (Figure~\ref{fig:rank-similarity}(c)).

\begin{takeawaybox}{Motivating Finding and Research Question}
\textbf{Finding.} In MoE models, summing \emph{routing-aware} single-expert distortions can rank joint allocations poorly, whereas \emph{routing-frozen} measurements substantially restore the ranking---a mismatch between how single-expert quantization distortion is best measured and how joint distortion is evaluated.\\[3pt]
\textbf{Research Question.} \emph{Why does ignoring routing changes during single-expert measurement better predict joint distortion under standard routing, and what signal should guide mixed-precision allocation?}
\end{takeawaybox}

To answer this question, we introduce an analytical framework for MoE quantization distortion. Specifically, we decompose the joint output distortion $D$ under standard (unfrozen) routing into two components: the \emph{fixed-route distortion} $H$ along the original expert selections (reflecting quantized expert outputs and updated gate weights), and a signed \emph{routing residual} $R=D-H$ capturing changes in which experts are selected. While prior work seeks to prevent or repair routing changes~\citep{chen2025moequant,deng2026gemq,park2026vsraq}, few studies quantify their contribution under joint quantization. Analyzing $H$ and $R$ reveals two key properties:
\begin{itemize}
\setlength{\itemsep}{2pt}
\setlength{\parskip}{0pt}
\item \textbf{Single-expert routing residuals largely cancel under joint quantization.} Quantizing different experts repeatedly flips the same bounded pool of fragile routing decisions, whereas joint quantization pays for each flip only once (on Qwen3.5-35B-A3B, the joint routing residual is only $0.3\%$ of the single-expert sum). Summing routing-aware scores ignores this cancellation and degrades allocation rankings.
\item \textbf{Fixed-route distortion dominates at low precision.} The relative dominance of $H$ and $R$ shifts with quantization precision: while $R$ accounts for most of $D$ at high precision, $H$ grows much faster than $R$ as precision drops. Consequently, when quantizing experts from full-precision checkpoints to $\le 4$ bits, $H$ accounts for most of $D$ and closely preserves its ranking ($\rho > 0.97$ across all analyzed models).
\end{itemize}

These findings directly motivate our two-stage allocator. Because fixed-route distortion is the right low-precision target and is approximately additive, Stage~1 minimizes summed single-expert fixed-route sensitivities. Moreover, because discrete Top-$K$ selection is piecewise constant and contributes no gradient, second-order (Hessian/Fisher) scores inherently target fixed-route rather than routing-aware distortion; a projected Fisher estimator scores all expert--precision pairs unbiasedly in one backward pass per calibration group. Stage~2 then jointly refines the allocation to compensate for omitted cross-expert interactions, using gradient-guided, budget-preserving precision transfers accepted only when they reduce standard-routing KL. Across Qwen3-30B-A3B, Qwen3.5-35B-A3B, and GPT-OSS-20B, this retains over $96\%$ of original accuracy on math benchmarks at 2 bits per expert weight and reaches $2.47\times$ FP16 ($1.56\times$ FP8 W8A8) serving throughput on Qwen3-30B-A3B.

\section{Problem Setup and Empirical Finding}
\label{sec:prelim}

\subsection{Expert-Wise Mixed-Precision Allocation}

Let $\calE$ denote the set of $N=|\calE|$ routed experts across all MoE layers. We quantize expert weights and keep routers and all other weights unchanged. A precision assignment $\bm b=(b_i)_{i\in\calE}$ with $b_i\in\calB$ replaces the weights $\bm\theta_i$ of each expert $i$ (the gate, up, and down projections of its MLP) by $Q_{b_i}(\bm\theta_i)$, inducing the weight perturbation $\Delta\bm\theta_i(b_i)=Q_{b_i}(\bm\theta_i)-\bm\theta_i$, where $Q_b$ specifies the quantizer (group size, clipping rule, and scale representation) and $b_i=0$ sets expert $i$'s weights to zero.

For a frozen token context $x$, let $p_0(\cdot\mid x)$ and $p_{\bm b}(\cdot\mid x)$ be the next-token distributions of the original model and of the quantized model under assignment $\bm b$, where both run with standard (unfrozen) routing, selecting experts from their own hidden states. Following standard practice for measuring quantization fidelity in language models~\citep{xu2021klmixed,fireworks2024kld,modelopt2026autoquantize}, we measure the distortion of an assignment by the forward KL divergence between the two output distributions,
\begin{equation}
 D(\bm b)=\E_{x\sim\calD}\Big[\KL\big(p_0(\cdot\mid x)\ \big\|\ p_{\bm b}(\cdot\mid x)\big)\Big],
 \label{eq:D}
\end{equation}
averaged over the evaluated next-token positions of a text distribution $\calD$ with contexts shared across configurations. Because all routed experts within a model have equal size and non-expert weights are held fixed across allocations, expert-wise mixed-precision quantization minimizes distortion under an average bit budget $\bar b$:
\begin{equation}
 \min_{\bm b}\ D(\bm b)
 \quad\text{subject to}\quad
 b_i\in\calB,\qquad
 \bar c(\bm b):=\frac{1}{N}\sum_{i\in\calE}c(b_i)\ \le\ \bar b,
 \label{eq:budget}
\end{equation}
where $c(b)$ is the per-weight bit cost of precision $b$ (in our experiments, the nominal precision $c(b)=b$, while reported serving memory also includes group-scale and zero-point metadata; Appendix~\ref{app:details}).

\subsection{Freezing Routing Improves Additive Scoring}
\label{sec:motivation}

\paragraph{Additive scoring fails under routing-aware measurement.}
Since Eq.~\eqref{eq:budget} has up to $|\calB|^{N}$ assignments, mixed-precision methods replace $D(\bm b)$ with an additive surrogate $\sum_{i\in\calE}D_i(b_i)$, where $D_i(b)$ is the \emph{routing-aware} single-expert distortion of quantizing only expert $i$ to precision $b$ under standard routing. Prior work obtains $D_i(b)$ by direct measurement~\citep{li2024quantmoe,modelopt2026autoquantize} or gradient/curvature approximations~\citep{dong2019hawq,dong2020hawqv2,kim2024squeezellm,li2023llmmq,deng2026gemq}.

We test this surrogate on OLMoE-1B-7B, Qwen3-30B-A3B, and Qwen3.5-35B-A3B at uniform INT4 (group size $128$), writing $D(S)$ and $D(i)$ for quantizing a subset $S$ or a single expert $i$. Across $100$ random half-expert subsets $S$ (Appendix~\ref{app:details}), the additive surrogate ranks dense-model layer-MLP assignments accurately ($\rho \in [0.95, 0.99]$, Figure~\ref{fig:rank-similarity}(a)),\footnote{Because dense models lack experts, the quantization unit differs across architectures and this contrast is suggestive; the controlled comparison is the routing-frozen intervention on the same MoE units.} yet degrades sharply on MoE models ($\rho = 0.68$, $0.36$, and $-0.20$; Figure~\ref{fig:rank-similarity}(b))---even with exact single-expert measurements.

\paragraph{Freezing expert selection restores ranking.}
A key difference between dense and MoE models is discrete Top-$K$ routing, whose expert selections can shift under quantization. To test whether these routing changes drive this degradation, we repeat the same single-expert measurements with every layer's Top-$K$ expert selection mask frozen to that of the original model (the \emph{routing-frozen} regime; Appendix~\ref{app:interaction}), while still computing quantized hidden states, expert outputs, and renormalized gate coefficients. This defines the \emph{fixed-route distortion}
\begin{equation}
 H(\bm b)=\E_{x\sim\calD}\Big[\KL\big(p_0(\cdot\mid x)\ \big\|\ p^{\fix}_{\bm b}(\cdot\mid x)\big)\Big],
 \label{eq:H}
\end{equation}
with $H_i(b)$, $H(S)$, and $H(i)$ defined analogously. Summing routing-frozen scores $\sum_{i\in S}H(i)$ raises Spearman correlation with true joint distortion $D(S)$ to $0.98$, $0.95$, and $0.61$ (Figure~\ref{fig:rank-similarity}(c)), even though deployed models use unfrozen routing.

\begin{takeawaybox}{Takeaway 1: What to Measure in MoE}
\emph{Conventional view:} scoring allocations for a deployed MoE model requires \emph{routing-aware} single-expert measurements under standard routing. \emph{Our finding:} even exact routing-aware single-expert measurements can rank joint allocations poorly, whereas \emph{routing-frozen} measurements restore strong rank correlation.
\end{takeawaybox}

\section{Understanding the Phenomenon: Exact Distortion Decomposition}
\label{sec:analysis}

\begin{table}[!t]
\centering
\small
\renewcommand{\arraystretch}{0.92}
\caption{How well each component's summed single-expert value predicts its own measured joint value, over the $100$ INT4 configurations of Figure~\ref{fig:rank-similarity}. Across all three models, negative routing interactions cancel $93.7$--$99.7\%$ of $\sum_i R(i)$ and destroy its ranking, whereas $\sum_i H(i)$ preserves the ranking of $H(S)$ far better.}
\label{tab:component-ranking}
\begin{tabular*}{\linewidth}{@{\extracolsep{\fill}}lcccc@{}}
\toprule
 & \multicolumn{2}{c}{Spearman correlation} & \multicolumn{2}{c}{Surviving fraction} \\
\cmidrule(lr){2-3}\cmidrule(lr){4-5}
 & $\rho\big(\sum_i H(i),\,H(S)\big)$ & $\rho\big(\sum_i R(i),\,R(S)\big)$
 & $\frac{\sum_i H(i)+I_H}{\sum_i H(i)}$ & $\frac{\sum_i R(i)+I_R}{\sum_i R(i)}$ \\[2pt]
\midrule
OLMoE-1B-7B & \textbf{0.99} & 0.51 & $\mathbf{84.9\%}$ & $6.3\%$ \\
Qwen3-30B-A3B & \textbf{0.95} & 0.31 & $\mathbf{21.5\%}$ & $0.83\%$ \\
Qwen3.5-35B-A3B & \textbf{0.60} & $-0.04$ & $\mathbf{9.1\%}$ & $0.29\%$ \\
\bottomrule
\end{tabular*}
\end{table}

\paragraph{Decomposing distortion into fixed-route and routing components.}
At the output level (per-layer split in Appendix~\ref{app:interaction}, Eq.~\eqref{eq:fix-op}), we decompose standard-routing distortion $D(\bm b)$ exactly into the fixed-route distortion $H(\bm b)$ of Eq.~\eqref{eq:H} and a signed \emph{routing residual} $R(\bm b)$:
\begin{equation}
\begin{aligned}
 D(\bm b)&=H(\bm b)+R(\bm b),\\[2pt]
 H(\bm b)&:=\E_{x\sim\calD}\Big[\KL\big(p_0\,\big\|\,p^{\fix}_{\bm b}\big)\Big],
 \qquad
 R(\bm b):=\E_{x\sim\calD}\Big[\KL\big(p_0\,\big\|\,p_{\bm b}\big)-\KL\big(p_0\,\big\|\,p^{\fix}_{\bm b}\big)\Big],
\end{aligned}
 \label{eq:model-decomposition}
\end{equation}
omitting $(\cdot\mid x)$ for brevity. Because $R(\bm b)$ is signed, rerouting can amplify or offset fixed-route error, and any upstream-to-router coupling falls into $R$. For a uniformly quantized subset $S$, splitting $H(S)$ and $R(S)$ into single-expert sums and omitted interactions yields
\begin{equation}
 D(S)=\underbrace{\sum_{i\in S}H(i)}_{\text{single-expert fixed-route}}
 +\underbrace{I_H(S)}_{\text{fixed-route interaction}}
 +\underbrace{\sum_{i\in S}R(i)}_{\text{single-expert routing}}
 +\underbrace{I_R(S)}_{\text{routing interaction}},
 \label{eq:four-term}
\end{equation}
with $I_H(S):=H(S)-\sum_{i\in S}H(i)$ and $I_R(S):=R(S)-\sum_{i\in S}R(i)$. Here, the routing-aware additive score is $\sum_{i\in S}D(i)=\sum_{i\in S}H(i)+\sum_{i\in S}R(i)$, whereas the routing-frozen additive score $\sum_{i\in S}H(i)$ drops $\sum_{i\in S}R(i)$.

\paragraph{Why routing-aware additive scoring breaks down.}
Measuring all four terms of Eq.~\eqref{eq:four-term} on the $100$ half-expert INT4 configurations of Section~\ref{sec:motivation} reveals two mechanisms. First (Table~\ref{tab:component-ranking}), the routing interaction $I_R$ is strongly negative and cancels $93.7$--$99.7\%$ of $\sum_i R(i)$ (leaving $<1\%$ on the two larger models) while collapsing its rank correlation, whereas $\sum_i H(i)$ tracks $H(S)$ far better. Second (Table~\ref{tab:joint-ranking}), rebuilding $D(S)$ term by term shows that $H(S)=\sum_i H(i)+I_H$ already achieves $\rho\ge 0.978$ with $D(S)$ on all three models, carrying essentially all ranking information. Yet adding uncancelled $\sum_i R(i)$ onto $H(S)$ immediately collapses $\rho$ back to $-0.205$--$0.696$, matching the routing-aware baseline until $I_R$ cancels it. Including single-expert routing residuals without their cancelling interaction is therefore strictly worse than ignoring routing.

\begin{table}[!t]
\centering
\small
\renewcommand{\arraystretch}{0.92}
\caption{Spearman correlation with the measured joint distortion $D(S)$, over the same $100$ configurations, as the additive baseline is rebuilt one term of Eq.~\eqref{eq:four-term} at a time.}
\label{tab:joint-ranking}
\setlength{\tabcolsep}{3pt}
\begin{tabular*}{\linewidth}{@{\extracolsep{\fill}}lcccclccc@{}}
\toprule
 & \multicolumn{4}{c}{Terms included} & & \multicolumn{3}{c}{Spearman $\rho$ with $D(S)$} \\
\cmidrule(lr){2-5}\cmidrule(lr){7-9}
 & $\textstyle\sum_i H(i)$ & $I_H$ & $\textstyle\sum_i R(i)$ & $I_R$ & Score & OLMoE & Qwen3-30B & Qwen3.5-35B \\
\midrule
\textit{Baseline} & \checkmark & & \checkmark & & $\sum_{i}D(i)$ & 0.684 & 0.363 & $-0.203$ \\
\midrule
 & \checkmark & & & & $\sum_{i}H(i)$ & 0.980 & 0.954 & 0.609 \\
 & \checkmark & \checkmark & & & $H(S)$ & \textbf{0.988} & \textbf{0.994} & \textbf{0.978} \\
 & \checkmark & \checkmark & \checkmark & & $H(S)+\sum_{i}R(i)$ & 0.696 & 0.379 & $-0.205$ \\
 & \checkmark & \checkmark & \checkmark & \checkmark & $D(S)$ & 1.000 & 1.000 & 1.000 \\
\bottomrule
\end{tabular*}
\end{table}

\begin{figure}[!t]
\centering
\includegraphics[height=0.495\textwidth,trim=6pt 6pt 6pt 6pt,clip]{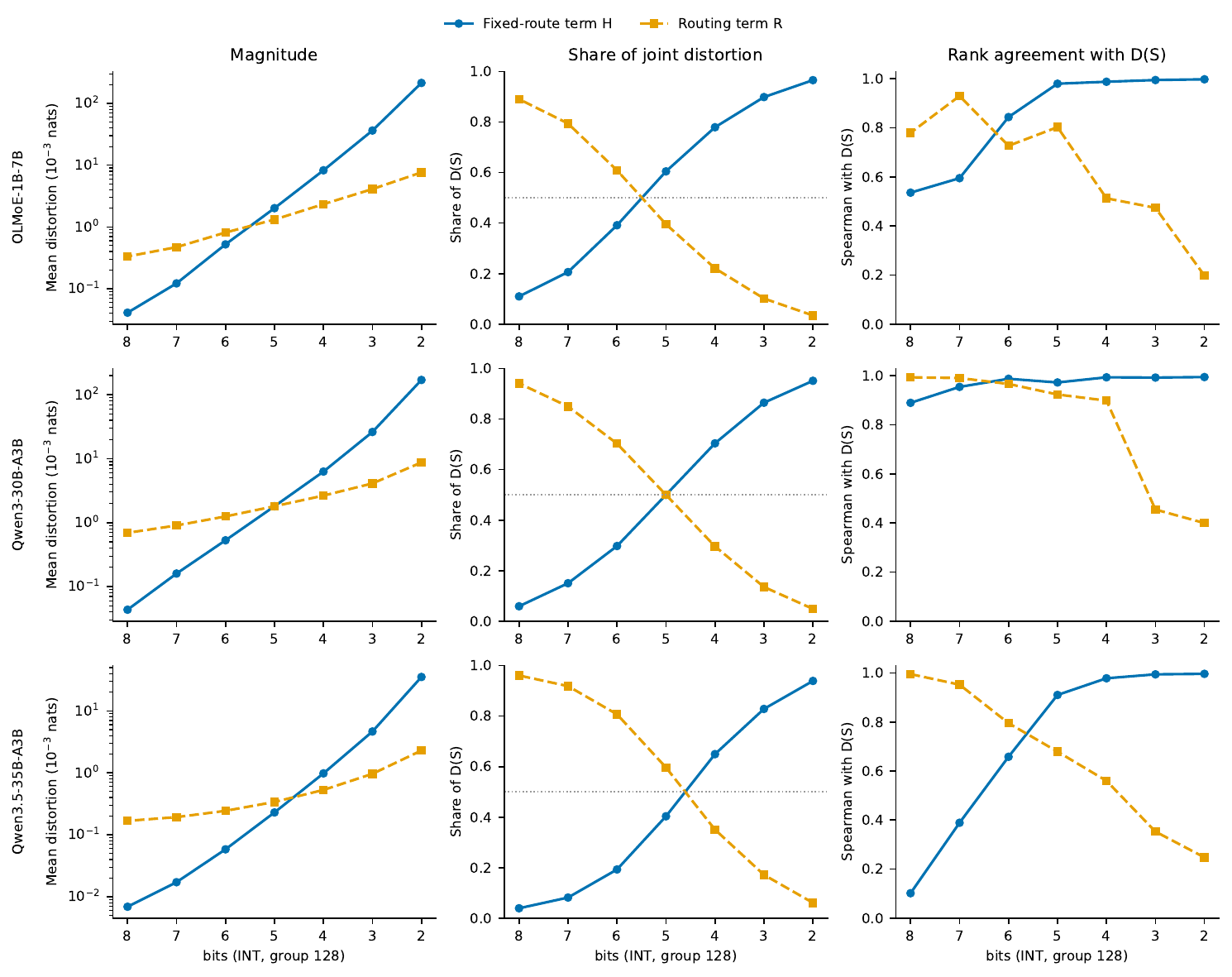}%
\hfill
\includegraphics[height=0.495\textwidth,trim=5pt 6pt 336pt 6pt,clip]{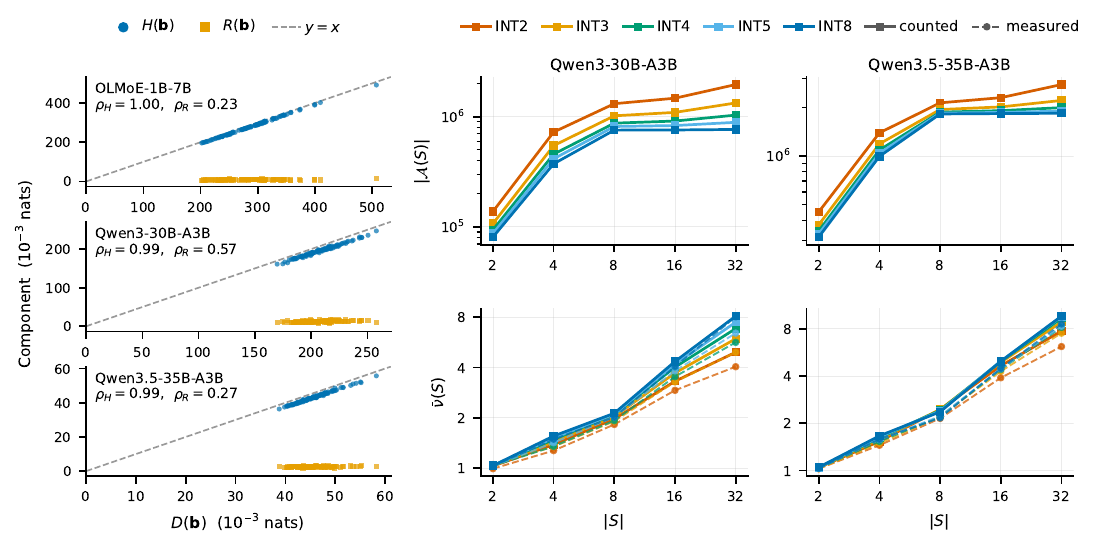}
\caption{Fixed-route distortion $H$ vs.\ routing residual $R$ at low precision, one row per model. Left three columns: sweep from INT8 down to INT2 with half the experts quantized (mean magnitude in log scale, share of $\E[D]$ with dotted line at $0.5$, and Spearman correlation with $D(S)$). Right column: $H(\bm b)$ and $R(\bm b)$ against $D(\bm b)$ over $100$ random 3-bit-average heterogeneous allocations sharing the same bit histogram (dashed line: $y=x$).}
\label{fig:precision-sweep}
\end{figure}

\paragraph{Fixed-route distortion dominates at low precision.}
To verify when $H$ is a valid proxy for $D$, we sweep bit widths from INT8 down to INT2 on the same half-expert subsets (Figure~\ref{fig:precision-sweep}, left). As precision falls, both components grow, but fixed-route distortion grows much faster: $\E[H]/\E[D]$ rises monotonically from $4$--$11\%$ at INT8 to over $90\%$ at INT2 (crossing $50\%$ around 4.6--5.5 bits), and $\rho(H,D)$ exceeds $0.978$ at 4 bits and below on every model. Thus, fixed-route distortion dominates specifically in the low-bit regime ($\le 4$ bits), where mixed-precision allocation is most needed to preserve accuracy.

On $100$ random 3-bit-average heterogeneous allocations with $b_i\in\{1,2,3,4\}$ sharing the same bit histogram, the separation is even sharper (Figure~\ref{fig:precision-sweep}, right): across all three models, $H$ accounts for over $94\%$ of mean distortion and ranks allocations almost exactly ($\rho(H,D)\ge 0.99$), while $R$ contributes under $6\%$ with weak rank correlation ($\rho(R,D)\le 0.57$). At low precision, minimizing $H$ is therefore closely aligned with minimizing $D$.

\begin{figure}[t]
\centering
\includegraphics[width=0.76\textwidth]{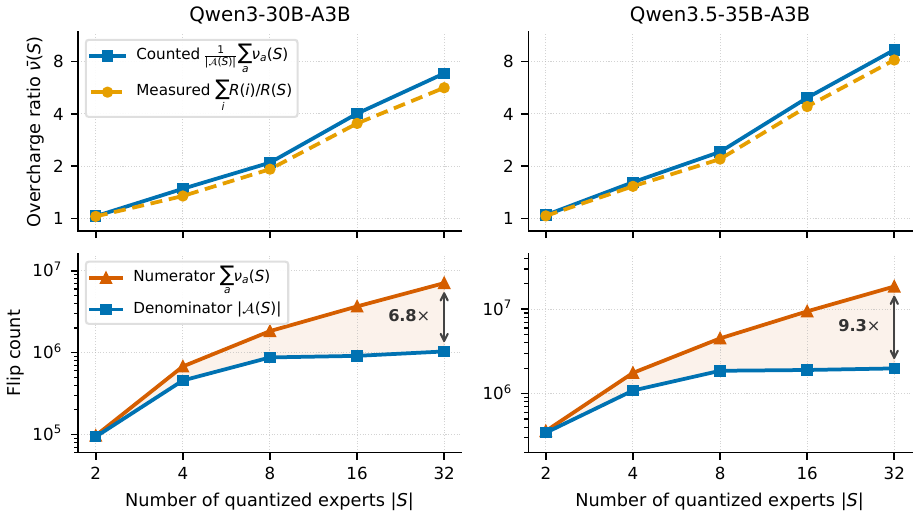}
\caption{Empirical validation of Eq.~\eqref{eq:multiplicity-main} on a 32-expert panel at INT4 (group size $128$), each point averaging four nested chains. Top: the counted flip-multiplicity ratio (solid, RHS of Eq.~\eqref{eq:multiplicity-main}) closely tracks the measured KL overcharge $\bar\nu(S)=\sum_{i\in S}R(i)/R(S)$ (dashed, LHS). Bottom: decomposing this validated ratio shows that the numerator $\sum_{a\in\mathcal A(S)}\nu_a(S)$ grows roughly linearly with $|S|$ while the denominator $|\mathcal A(S)|$ saturates, widening their ratio.}
\label{fig:mixed-corr}
\end{figure}

\paragraph{Mechanism explanation: why routing residuals barely accumulate.}
Why does $R(S)$ exhibit such strong negative interaction across experts, with $\sum_{i\in S}R(i)$ vastly exceeding $R(S)$? Because routers remain unquantized, a natural hypothesis is that Top-$K$ selection flips concentrate in a limited, shared subset of routing decisions across experts: if quantizing different experts repeatedly flips the same decisions, then summing $R(i)$ counts each shared flip multiple times whereas joint quantization incurs it only once. To test this hypothesis quantitatively, let $\mathcal A(S)=\{a_1,\dots,a_n\}$ be the token--layer routing decisions whose Top-$K$ selections change under joint quantization of $S$. Unfreezing these flips one by one from $p^{(0)}=p_S^{\fix}$ to $p^{(n)}=p_S$ telescopes the routing residual exactly into per-flip increments,
\begin{equation}
 R(S)=\sum_{k=1}^{n}r_{a_k}(S),
 \qquad
 r_{a_k}(S):=\E_x\Big[\KL\big(p_0\,\|\,p^{(k)}\big)-\KL\big(p_0\,\|\,p^{(k-1)}\big)\Big].
 \label{eq:telescoping-main}
\end{equation}
Let $\nu_a(S):=\sum_{i\in S}\ind[a\in\mathcal A(i)]$ count how many single-expert quantizations in $S$ flip decision $a$. If the flipped sets roughly merge ($\mathcal A(S)\approx\bigcup_{i\in S}\mathcal A(i)$) and each flip carries a roughly constant cost ($r_a(S)\approx r_a(i)\approx r_a$), then single-expert summation counts each $a\in\mathcal A(S)$ a total of $\nu_a(S)$ times while joint quantization counts it once, so their ratio satisfies
\begin{equation}
 \frac{\sum_{i\in S}R(i)}{R(S)}
 \;\approx\; \frac{\sum_{a\in\mathcal A(S)}\nu_a(S)\,r_a}{\sum_{a\in\mathcal A(S)}r_a}
 \;\approx\; \underbrace{\frac{1}{|\mathcal A(S)|}\sum_{a\in\mathcal A(S)}\nu_a(S)}_{\mathclap{\text{average number of times each flip is counted}}},
 \label{eq:multiplicity-main}
\end{equation}
where the second step assumes $\nu_a(S)$ and $r_a$ are roughly uncorrelated, turning the KL overcharge into a pure flip-counting ratio. On a 32-expert panel at INT4, Figure~\ref{fig:mixed-corr}~(top) confirms that this approximation is empirically accurate: the counted RHS closely tracks the measured KL overcharge $\sum_{i\in S}R(i)/R(S)$, matching the surviving fraction $R(S)/\sum_{i\in S}R(i)$ within $0.035$ MAE with no fitted parameters.

Because Eq.~\eqref{eq:multiplicity-main} holds closely, the KL overcharge directly reflects overlap across single-expert flips: it equals $1$ when quantizing different experts flips disjoint decisions, and grows large when different experts repeatedly flip the same decisions. Inspecting its numerator and denominator in Figure~\ref{fig:mixed-corr}~(bottom) reveals why the overcharge becomes large: as $|S|$ increases from $8$ to $32$, the summed single-expert flip count $\sum_{a}\nu_a(S)$ nearly quadruples, whereas the number of distinct joint flips $|\mathcal A(S)|$ saturates. Together, these findings suggest that the strong negative routing interaction $I_R(S)$ is largely explained by repeated counting of overlapping flips across experts, turning single-expert routing residuals into overcounting noise when summed.

\begin{takeawaybox}{Takeaway 2: Why Routing Breaks Additive Scoring}
\emph{Conventional view:} routing shifts are viewed as errors that accumulate across experts and should be captured in sensitivity scores. \emph{Our finding:} because quantizing different experts repeatedly flips the same bounded pool of fragile decisions, single-expert routing residuals strongly cancel under joint quantization, while at low precision fixed-route distortion dominates joint distortion and its ranking. Carrying uncancelled routing residuals into an additive score is worse than ignoring routing.
\end{takeawaybox}

\section{Method: Additive Initialization with Joint Refinement}
\label{sec:method}

Section~\ref{sec:analysis} establishes two properties at low precision: fixed-route distortion $H$ dominates $D$ and its single-expert sum $\sum_i H_i$ provides a strong additive proxy for $H$, yet additive scoring still omits some terms, including fixed-route interactions $I_H$ and the routing residual $R$. This directly motivates our two-stage allocator (Algorithm~\ref{alg:allocation}): Stage~1 initializes the allocation via multiple-choice knapsack over the sum of single-expert fixed-route sensitivities $\sum_i H_i(b_i)$, and Stage~2 iteratively refines it under standard (unfrozen) routing to correct the omitted terms. We next derive an efficient fixed-route sensitivity estimator (Section~\ref{sec:fisher}) and detail both stages (Section~\ref{sec:alloc}).

\subsection{Estimating Fixed-Route Sensitivity via Projected Fisher}
\label{sec:fisher}

\begin{figure}[!t]
\centering
\includegraphics[width=\textwidth]{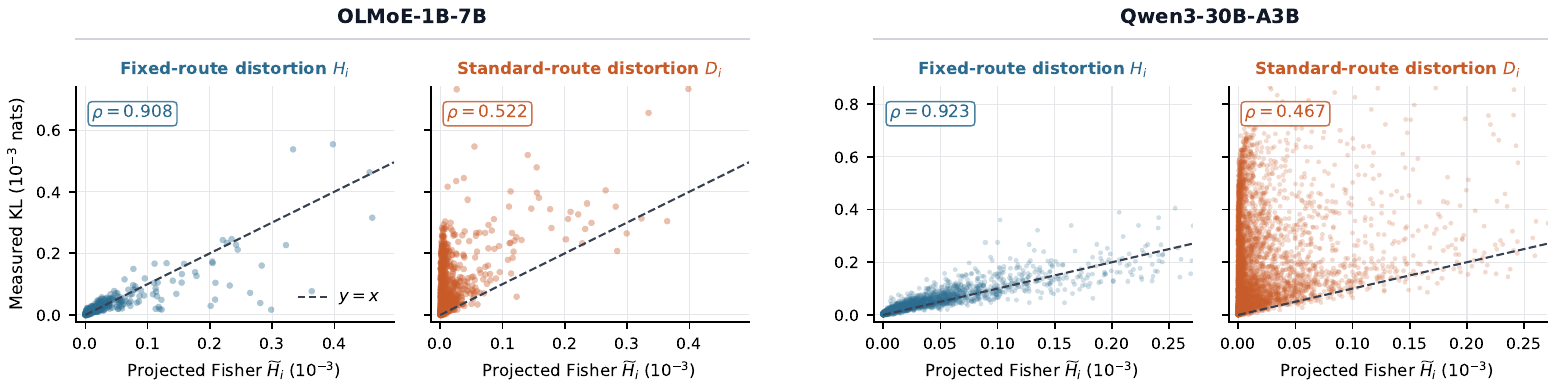}
\caption{Projected Fisher estimates $\widetilde H_i$ against measured fixed-route distortion $H_i$ (blue) and standard-route distortion $D_i$ (orange) across all routed experts on OLMoE-1B-7B ($N=1{,}024$, INT4 group $128$) and Qwen3-30B-A3B ($N=6{,}144$, INT2 group $16$). Axes are clipped at the 99th percentile for readability; Spearman correlations $\rho$ are computed over all experts.}
\label{fig:fisher-vs-hd}
\end{figure}

Directly measuring $H_i(b)$ for all $N|\calB|$ expert--precision pairs requires thousands of forward passes. We instead estimate all pairs simultaneously from gradients taken at the original weights $\bm\theta_0$.

\paragraph{Why Fisher scores target fixed-route distortion.}
Gradient-, Hessian-, and Fisher-based sensitivity scores are typically viewed as local approximations to routing-aware distortion $D_i$~\citep{dong2019hawq,kim2024squeezellm,deng2026gemq}. In MoE models, however, discrete Top-$K$ selection is piecewise constant and contributes no gradient, so derivatives at $\bm\theta_0$ propagate strictly along the original expert selections: what second-order sensitivity scores actually estimate is the \emph{fixed-route} distortion $H_i$---which Section~\ref{sec:analysis} showed is the right scoring target at low precision. Expanding $H_i(b)$ to second order around $\bm\theta_0$, the first-order term vanishes because the expected score under $p_0$ is zero, and the information-matrix identity replaces the expected Hessian with the Fisher matrix (Appendix~\ref{app:fisher}), giving
\begin{equation}
 H_i(b)\approx\tfrac12\,\E_x\E_{y\sim p_0(\cdot\mid x)}\!\left[\left(\nabla_{\bm\theta_i}\log p^{\fix}_{\bm\theta_0}(y\mid x)^\top\Delta\bm\theta_i(b)\right)^2\right].
 \label{eq:fisher-H}
\end{equation}
Because the gradient does not depend on $b$, a single gradient sample can be projected onto $\Delta\bm\theta_i(b)$ for every expert and candidate precision without materializing Fisher matrices.

\paragraph{Projected aggregation.}
Computing one backward pass per token remains costly ($n_{\mathrm{seq}}T$ passes over $n_{\mathrm{seq}}$ calibration sequences of length $T$). We partition the calibration set into $G$ groups $\mathcal G_g$ of $B$ sequences, independently sample a label $y_{s,t}\sim p_0(\cdot\mid x_{s,<t})$ at each evaluated position, and compute one aggregated fixed-route gradient per group at $\bm\theta_0$:
\begin{equation*}
 \ell_g(\bm\theta)=\frac{1}{\sqrt B}\sum_{s\in\mathcal G_g}\frac{1}{\sqrt{T_s}}\sum_{t=1}^{T_s}\log p^{\fix}_{\bm\theta}(y_{s,t}\mid x_{s,<t}),
 \qquad
 \widetilde{\bm g}_{g,i}=\nabla_{\bm\theta_i}\ell_g(\bm\theta)\big|_{\bm\theta=\bm\theta_0}.
\end{equation*}
Averaging the squared projections across the $G$ groups defines our \emph{projected Fisher} estimate of $H_i(b)$:
\begin{equation}
 \widetilde H_i(b)=\frac{1}{2G}\sum_{g=1}^{G}\left(\widetilde{\bm g}_{g,i}^{\top}\Delta\bm\theta_i(b)\right)^2.
 \label{eq:projected-fisher}
\end{equation}
Because each sampled token score has zero mean and labels are sampled independently across positions, all cross-token and cross-sequence terms vanish in expectation, making $\widetilde H_i(b)$ \emph{unbiased} for the calibration-set Fisher quadratic form (Appendix~\ref{app:unbiased}). Scoring all $N|\calB|$ expert--precision pairs requires only $G=n_{\mathrm{seq}}/B$ forward and backward passes (excluding computing $p_0$), versus $N|\calB|G$ forward passes for direct measurement and $n_{\mathrm{seq}}T$ backward passes for token-wise Fisher. Figure~\ref{fig:fisher-vs-hd} confirms empirically that $\widetilde H_i$ closely tracks measured fixed-route distortion $H_i$ ($\rho=0.908$ on OLMoE-1B-7B and $0.923$ on Qwen3-30B-A3B), whereas its correlation with standard-route distortion $D_i$ drops to $0.522$ and $0.467$.

\begin{takeawaybox}{Takeaway 3: What Second-Order Scores Measure in MoE}
\emph{Conventional view:} Fisher and Hessian scores are treated as approximations to directly measuring single-expert distortion $D_i$ under standard routing. \emph{Our finding:} because discrete \mbox{Top-$K$} selection has zero gradient, these second-order scores inherently estimate fixed-route distortion $H_i$---the right target at low precision---rather than $D_i$.
\end{takeawaybox}

\subsection{Two-Stage Precision Allocation}
\label{sec:alloc}

\paragraph{Stage 1: Knapsack initialization.}
Given the $G$ projected gradients computed at $\bm\theta_0$ in Section~\ref{sec:fisher}, we evaluate Eq.~\eqref{eq:projected-fisher} across all experts $i\in\calE$ and candidate precisions $b\in\calB$ (including pruning at $b=0$) by projecting each perturbation $\Delta\bm\theta_i(b)=Q_b(\bm\theta_{0,i})-\bm\theta_{0,i}$ onto the cached gradients, yielding the full $N\times|\calB|$ fixed-route sensitivity table without additional model passes. We then select one precision per expert by solving the multiple-choice knapsack problem under the average bit budget of Eq.~\eqref{eq:budget}:
\begin{equation}
 \bm b\in\arg\min_{\bm b\in\calB^N}\ \sum_{i\in\calE}\widetilde H_i(b_i)
 \quad\text{s.t.}\quad \bar c(\bm b)\le\bar b.
 \label{eq:init}
\end{equation}
Because all routed experts have identical parameter counts and $c(b)=b$ takes small integer values, Eq.~\eqref{eq:init} is solved exactly in negligible CPU time (milliseconds via integer linear programming or dynamic programming) with no evaluations of complete quantized configurations. Guided by the fixed-route signal that dominates at low precision, Stage~1 already concentrates bits on sensitive experts and provides a strong initialization for joint refinement.

\paragraph{Stage 2: Joint refinement under standard routing.}
To account for cross-expert interactions omitted by Stage~1, we run local search over complete allocations via budget-preserving bit transfers: raising expert $i$ by $k$ bits and lowering expert $j$ by $k$ bits ($1\le k\le 4$). At each step $t$ around the current quantized weights $\bm\theta^{(t)}$, we separate \emph{proposal} from \emph{acceptance} (Algorithm~\ref{alg:allocation}). Along active expert selections, reusing $P$ shared projected-gradient probes $\bm r^{(t)}_{s,i}$ yields $u^{(k)}_{s,i}=(\bm r^{(t)}_{s,i})^\top\Delta\bm\theta_i^{+k}$ and $d^{(k)}_{s,j}=(\bm r^{(t)}_{s,j})^\top\Delta\bm\theta_j^{-k}$ and a local quadratic score capturing both the non-zero first-order gradient $\bm g^{(t)}_i=\nabla_{\bm\theta_i}D(\bm\theta^{(t)})$ and pairwise curvature:
\begin{equation}
 \widehat{\Delta D}_{i,j}^{(k)}
 =\big(\bm g_i^{(t)}\big)^{\!\top}\Delta\bm\theta_i^{+k}+\tfrac{1}{2P}\|\bm u_i^{(k)}\|^2
 +\big(\bm g_j^{(t)}\big)^{\!\top}\Delta\bm\theta_j^{-k}+\tfrac{1}{2P}\|\bm d_j^{(k)}\|^2
 +\tfrac{1}{P}\big(\bm u_i^{(k)}\big)^{\!\top}\bm d_j^{(k)}.
 \label{eq:stage2-proposal}
\end{equation}
For each $k$, we shortlist the top $64$ upward and downward experts, score pairs with Eq.~\eqref{eq:stage2-proposal}, deduplicate across $k$ to keep the top $32$ candidates (Appendix~\ref{app:refinement}), evaluate them in parallel under exact standard-routing KL $D$, accept the best strictly improving move, and stop when no candidate improves $D$.

\begin{algorithm}[t]
\caption{Two-stage mixed-precision allocation}
\label{alg:allocation}
\small
\begin{algorithmic}[1]
\Require Candidate precisions $\calB$, average bit budget $\bar b$, projected Fisher scores $\widetilde H_i(b)$
\Ensure Precision allocation $\bm b$
\State $\bm b\gets\arg\min_{\bm b\in\calB^N,\ \bar c(\bm b)\le\bar b}\ \sum_{i\in\calE}\widetilde H_i(b_i)$ \Comment{Stage 1: knapsack initialization}
\State $D_{\mathrm{cur}}\gets D(\bm b)$
\While{true} \Comment{Stage 2: joint refinement under standard routing}
  \State Build local quadratic model at current allocation $\bm b$ via Eq.~\eqref{eq:stage2-proposal}
  \State Propose top-$32$ deduplicated budget-preserving bit transfers $\bm b'$ across $k\in\{1,\dots,4\}$
  \State $\widetilde{\bm b}\gets\arg\min_{\bm b'}D(\bm b')$ \Comment{exact standard-routing KL, evaluated in parallel}
  \State \textbf{if} $D(\widetilde{\bm b})\ge D_{\mathrm{cur}}$ \textbf{then break}
  \State $\bm b\gets\widetilde{\bm b}$;\ $D_{\mathrm{cur}}\gets D(\widetilde{\bm b})$
\EndWhile
\State \Return $\bm b$
\end{algorithmic}
\end{algorithm}

\section{Experiments}
\label{sec:experiments}

\subsection{Setup}

We evaluate Qwen3-30B-A3B, Qwen3.5-35B-A3B, and GPT-OSS-20B. We quantize the gate, up, and down projections of routed experts and keep routers and all other weights in their original precision. The candidate set is $\calB=\{0,1,2,3,4\}$ with group size $128$. To isolate the effect of allocation, all allocation methods use the same RTN quantizer. The calibration set consists of $128$ sequences of $2{,}048$ tokens drawn from DAPO training prompts with reference-model responses. We report held-out output KL divergence under standard routing and avg@8 accuracy on MATH500, AMC23, and AIME25. Baselines are uniform precision with RTN and GPTQ~\citep{frantar2023gptq}, and GEMQ~\citep{deng2026gemq}.

\subsection{Main Results}

\begin{table*}[t]
  \centering
  \caption{Accuracy on three math benchmarks, averaging correctness over eight independent completions per question. Bits is the nominal average routed-expert weight precision; GEMQ and ours use RTN. Bold marks the best result per model and budget. Appendix~\ref{app:details} gives the scoring details.}
  \label{tab:exp-main}
  \small
  \setlength{\tabcolsep}{3pt}
  \renewcommand{\arraystretch}{0.94}
  \begin{tabularx}{\linewidth}{@{}llr*{4}{>{\centering\arraybackslash}X}@{}}
    \toprule
    \multirow{2}{*}{Model} & \multirow{2}{*}{Method} &
    \multirow{2}{*}{Bits} & \multicolumn{4}{c}{Avg@8 accuracy (\%) $\uparrow$} \\
    \cmidrule(l){4-7}
    & & & MATH500 & AMC23 & AIME25 & Avg. \\
    \midrule
    \multirow{7}{*}{\shortstack{Qwen3\\30B-A3B}} & FP16 & 16 & 96.85 & 98.44 & 74.17 & 89.82 \\
    \cmidrule(l){2-7}
     & Uniform + RTN & 2 & 76.40 & 61.25 & 22.50 & 53.38 \\
     & Uniform + GPTQ & 2 & 90.60 & 90.00 & 56.67 & 79.09 \\
     & GEMQ & 2 & 86.89 & 89.69 & 64.17 & 80.25 \\
     & \cc\textbf{Ours} & \cc 2 & \cc\textbf{96.50} & \cc\textbf{96.88} & \cc\textbf{65.83} & \cc\textbf{86.40} \\
    \cmidrule(l){2-7}
     & GEMQ & 1.5 & 86.44 & 89.69 & 60.42 & 78.85 \\
     & \cc\textbf{Ours} & \cc 1.5 & \cc\textbf{92.48} & \cc\textbf{95.63} & \cc\textbf{66.67} & \cc\textbf{84.93} \\
    \midrule
    \multirow{7}{*}{\shortstack{Qwen3.5\\35B-A3B}} & FP16 & 16 & 95.98 & 99.06 & 84.17 & 93.07 \\
    \cmidrule(l){2-7}
     & Uniform + RTN & 2 & 72.40 & 70.00 & 35.00 & 59.13 \\
     & Uniform + GPTQ & 2 & 81.50 & 91.88 & 63.33 & 78.90 \\
     & GEMQ & 2 & \textbf{93.32} & 98.44 & \textbf{85.00} & \textbf{92.25} \\
     & \cc\textbf{Ours} & \cc 2 & \cc 91.78 & \cc\textbf{99.06} & \cc 82.08 & \cc 90.97 \\
    \cmidrule(l){2-7}
     & GEMQ & 1.5 & 80.48 & 92.50 & \textbf{81.67} & 84.88 \\
     & \cc\textbf{Ours} & \cc 1.5 & \cc\textbf{86.03} & \cc\textbf{94.38} & \cc 77.92 & \cc\textbf{86.11} \\
    \midrule
    \multirow{7}{*}{\shortstack{GPT-OSS\\20B}} & Native MXFP4 & 4 & 95.90 & 98.75 & 78.33 & 90.99 \\
    \cmidrule(l){2-7}
     & GEMQ & 2.5 & 94.73 & 96.88 & \textbf{69.58} & 87.06 \\
     & \cc\textbf{Ours} & \cc 2.5 & \cc\textbf{95.18} & \cc\textbf{97.19} & \cc 69.17 & \cc\textbf{87.18} \\
    \cmidrule(l){2-7}
     & Uniform + RTN & 2 & 4.40 & 5.63 & 0.00 & 3.34 \\
     & Uniform + GPTQ & 2 & 86.40 & 87.50 & 41.67 & 71.86 \\
     & GEMQ & 2 & 91.70 & 92.81 & 54.58 & 79.70 \\
     & \cc\textbf{Ours} & \cc 2 & \cc\textbf{96.50} & \cc\textbf{97.19} & \cc\textbf{69.17} & \cc\textbf{87.62} \\
    \bottomrule
  \end{tabularx}
\end{table*}

Table~\ref{tab:exp-main} reports avg@8 accuracy across all three models. At an average of 2 bits per expert weight, our allocation loses only $2.10$--$3.42$ percentage points relative to the original models (mean drop $2.96$ points), whereas uniform 2-bit RTN collapses on every model. Even using plain RTN, expert-wise allocation beats uniform 2-bit GPTQ by $7.31$, $12.07$, and $15.76$ percentage points across the three models, showing that allocation recovers most low-bit loss with the same quantizer.

Under the same RTN quantizer and bit budgets, our method outperforms GEMQ in five of six model--budget settings and leads on AMC23 in every setting. At 2 bits, it beats GEMQ by $6.15$ points on Qwen3-30B-A3B and $7.92$ points on GPT-OSS-20B (including $+14.59$ on AIME25); the sole exception is Qwen3.5-35B-A3B at 2 bits, where GEMQ leads by $1.28$ points overall. The advantage widens at tighter budgets: at 1.5 bits, our method leads GEMQ by $6.08$ points on Qwen3-30B-A3B (still $5.84$ points above uniform 2-bit GPTQ) and overtakes GEMQ on Qwen3.5-35B-A3B by $1.23$ points, while on GPT-OSS-20B dropping from 2.5 to 2 bits leaves our average unchanged ($87.18\%\to 87.62\%$) as GEMQ falls by $7.36$ points.

\subsection{Ablations}
\label{sec:ablations}

\begin{figure}[t]
\centering
\includegraphics[width=\textwidth]{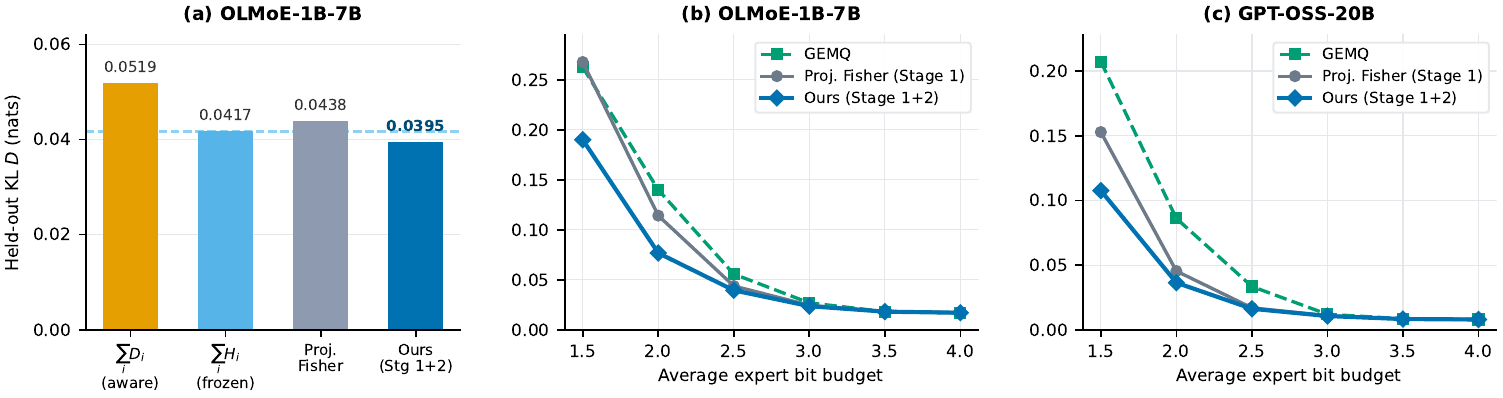}
\caption{Ablation of Stage-1 scoring targets and Stage-2 refinement, measured as held-out standard-routing KL $D$ (lower is better). (a)~OLMoE-1B-7B at a $2.5$-bit budget, comparing measured routing-aware $\sum_i D_i$, measured routing-frozen $\sum_i H_i$ (dashed line), Stage-1 projected Fisher $\sum_i\widetilde H_i$, and Stage-1+2 refinement. (b--c)~Budget sweep ($1.5$--$4$ bits) on OLMoE-1B-7B and GPT-OSS-20B comparing GEMQ, Stage-1 projected Fisher, and Stage-1+2 refinement.}
\label{fig:init-ablation}
\end{figure}

\paragraph{Sensitivity target and stage breakdown.}
Figure~\ref{fig:init-ablation} evaluates both stages across scoring targets and bit budgets. On OLMoE-1B-7B at $2.5$ bits (Figure~\ref{fig:init-ablation}(a)), routing-aware $\sum_i D_i$ increases held-out KL by $24\%$ over routing-frozen $\sum_i H_i$ ($0.0519$ vs.\ $0.0417$), confirming at the allocation level that uncancelled routing residuals degrade knapsack selection; Stage-1 projected Fisher closes most of the gap ($0.0438$), and Stage-2 refinement surpasses even exact $\sum_i H_i$ ($0.0395$). Across the $1.5$--$4$-bit sweep (Figure~\ref{fig:init-ablation}(b--c)), Stage-1 projected Fisher outperforms GEMQ across $2$--$3$ bits on OLMoE-1B-7B and at every budget $\le 3$ bits on GPT-OSS-20B, while Stage-2 refinement delivers the largest gains as budgets tighten---cutting KL by $29$--$33\%$ over Stage~1 at $1.5$--$2$ bits on OLMoE-1B-7B ($0.2678\to 0.1900$ and $0.1142\to 0.0768$, $28$--$45\%$ below GEMQ) and by $30\%$ at $1.5$ bits on GPT-OSS-20B ($0.1528\to 0.1076$, $48\%$ below GEMQ).

\begin{table}[t]
\centering
\small
\caption{Agreement with measured single-expert fixed-route distortion $H_i$ on Qwen3-30B-A3B at INT2 (group size $16$, FP16), over all $6{,}144$ experts and $256$ sampled responses. Time is measured on four H100 GPUs (excluding model loading).}
\label{tab:fisher-comparison}
\begin{tabular}{lccc}
\toprule
Method & Time (min) & Spearman & Pearson \\
\midrule
Direct measurement & 1040.00 & 1.000 & 1.000 \\
Naive aggregated Fisher & 3.65 & 0.902 & 0.462 \\
Projected Fisher & 3.60 & 0.923 & 0.935 \\
\bottomrule
\end{tabular}
\end{table}

\paragraph{Cost of estimating each expert's sensitivity.}
Table~\ref{tab:fisher-comparison} compares the projected Fisher estimator with direct measurement of $H_i$ and with naive gradient aggregation without independent label sampling. Both aggregated estimators are nearly $290\times$ faster than direct single-expert measurement. Naive aggregation preserves ranks reasonably but distorts magnitudes (Pearson $0.462$), because cross-token terms do not vanish; projected Fisher removes them in expectation and achieves a Pearson correlation of $0.935$. Rank agreement is limited mainly by numerical noise in the FP16 measurement of $H_i$: on $48$ experts, subtracting the measured noise floor raises the Spearman correlation from $0.92$ to $0.985$.

\begin{figure}[t]
\centering
\includegraphics[width=0.95\textwidth]{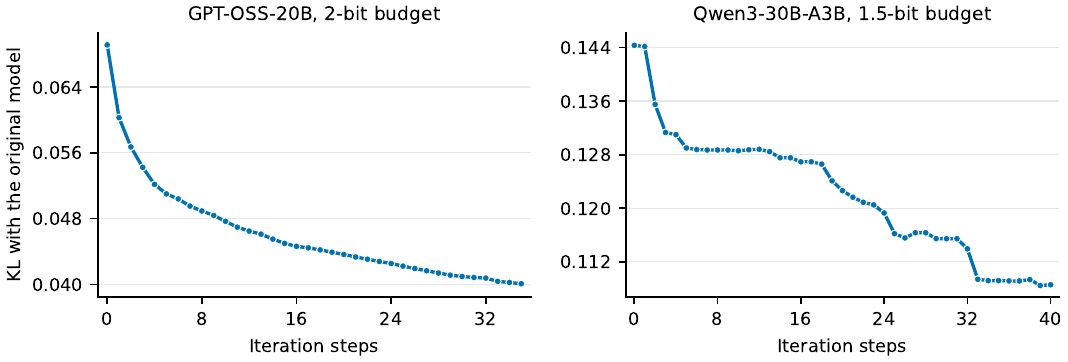}
\caption{KL with the original model during refinement. Step $0$ is the Stage-1 initialization; each iteration step evaluates at most $32$ candidate allocations and leaves the curve flat when none of them improves on the incumbent. Left: GPT-OSS-20B at a 2-bit budget, calibration-panel KL $0.0691\to0.0401$ ($-42\%$) over $35$ steps. Right: Qwen3-30B-A3B at a 1.5-bit budget, held-out KL $0.1443\to0.1086$ ($-25\%$), still improving at the $40$-step cap ($1{,}281$ KL evaluations, $27.7$ GPU-hours on H20).}
\label{fig:refinement}
\end{figure}

\paragraph{Effect of joint refinement.}
Figure~\ref{fig:refinement} confirms that interactions omitted by Stage~1 remain substantial at low budgets: refinement cuts GPT-OSS-20B KL by $42\%$, mostly within ten steps. On Qwen3-30B-A3B, gains scale with budget tightness: at 2 bits Stage~1 is already near-optimal ($0.0451\to 0.0446$, $-1.1\%$ in $13$ converged steps), whereas at 1.5 bits refinement removes $25\%$ of held-out KL and is still improving at $40$ steps. Refinement thus helps most where additive scoring is weakest.

\subsection{Serving Throughput}
\label{sec:runtime}

\begin{table*}[t]
  \centering
  \small
  \renewcommand{\arraystretch}{0.94}
  \setlength{\tabcolsep}{7pt}
  \caption{Serving comparison on Qwen3-30B-A3B under an equal total GPU-memory budget, with 8{,}192 input tokens, 2{,}048 output tokens, and $60$ concurrent requests. Both W4A16 and mixed precision execute with the Marlin backend in vLLM.}
  \label{tab:runtime}
  \begin{tabular}{lrrrr}
    \toprule
    Metric & FP16 & FP8 W8A8 & W4A16 (Marlin) & Mixed (avg.\ 2-bit) \\
    \midrule
    Model residency (GiB) & 56.88 & 29.04 & 17.22 & \textbf{11.56} \\
    KV-cache capacity (GiB) & 11.47 & 39.31 & 51.12 & \textbf{56.77} \\
    Output throughput (tokens/s) & $508.9\pm5.7$ & $804.0\pm3.4$ & $1118.9\pm5.1$ & $\mathbf{1254.6\pm5.5}$ \\
    Throughput relative to FP16 & $1.00\times$ & $1.58\times$ & $2.20\times$ & $\mathbf{2.47\times}$ \\
    p95 time to first token (s) & 204.59 & 105.17 & 19.49 & \textbf{19.14} \\
    p95 request latency (s) & 240.88 & 153.01 & 105.94 & \textbf{98.25} \\
    Preemptions per cohort & 11 & 10 & 6 & \textbf{0} \\
    \bottomrule
  \end{tabular}
\end{table*}

We implement mixed-precision expert execution in vLLM with packed weights and the Marlin backend (W4A16 and mixed precision) on one H100 80\,GB GPU under identical prompts, greedy decoding, FP16 KV cache, and equal total memory (Appendix~\ref{app:details}). Mixed precision reaches $1{,}254.6$ output tokens/s---$2.47\times$ FP16, $1.56\times$ FP8 W8A8, and $1.12\times$ W4A16 (Table~\ref{tab:runtime})---while its smaller footprint expands KV-cache capacity, eliminates preemptions, and lowers p95 latency by $7.3\%$ over W4A16 (including memory-capacity and scheduling effects). Because residency and kernel dispatch depend only on the precision histogram rather than which expert receives which precision, these timings hold for any allocation sharing the same bit distribution.

\section{Related Work}
\label{sec:related}

\paragraph{Sensitivity estimation for mixed-precision quantization.}
Direct estimators quantize one module at a time to measure output change~\citep{li2024quantmoe}. Production toolkits treat gradient scores as faster substitutes: ModelOpt's AutoQuantize contrasts $16$-minute gradient scoring with $14$-hour KL measurement on a $35$B MoE model and notes cross-module interactions as open~\citep{modelopt2026autoquantize}. Prior scalable proxies use activation statistics~\citep{lin2024awq}, first-order or Taylor expansions~\citep{li2023llmmq}, Hessian spectra/traces~\citep{dong2019hawq,dong2020hawqv2}, and Fisher information~\citep{kim2024squeezellm}; see also~\citet{nagel2020white,li2021brecq}. Designed to approximate directly measured output change, these gradient scores in MoE actually estimate fixed-route distortion---a deviation that helps at low precision.

\paragraph{Quantization of MoE models.}
Granularity studies show MoE components require heterogeneous precisions~\citep{li2024quantmoe}, and MoEQuant mitigates calibration--routing mismatch via expert-balanced sampling and affinity-guided quantization~\citep{chen2025moequant}. For mixed-precision allocation, MC-MoE uses linear programming~\citep{huang2024pmq}, MxMoE balances sensitivity, activation frequency, and hardware cost~\citep{duanmu2025mxmoe}, GEMQ pairs global Fisher allocation with router fine-tuning~\citep{deng2026gemq}, and~\citet{park2026vsraq} align quantized routing to the original model. Whereas prior work treats routing shifts as errors to prevent or repair, our decomposition shows that at low precision the joint routing residual is small because single-expert routing effects largely cancel.

\section{Conclusion}

We studied what sensitivity signal should guide mixed-precision allocation in MoE models. While summing single-expert distortions under standard routing can rank joint allocations poorly, freezing the original routing during single-expert measurement predicts joint distortion far better. Decomposing distortion into a fixed-route component and a routing residual explains why: single-expert routing residuals largely cancel across experts, whereas fixed-route distortion dominates at low precision. Guided by this insight, our two-stage allocator---combining Fisher-based fixed-route initialization with joint refinement---achieves strong low-bit accuracy and substantial serving throughput gains.

\bibliographystyle{plainnat}
\bibliography{references}

\clearpage
\appendix
\renewcommand{\theequation}{A\arabic{equation}}
\setcounter{equation}{0}

\section{MoE Layer Notation and Expansion of Interaction Terms}
\label{app:interaction}

\paragraph{Effect of upstream quantization on an MoE layer's output.}
Consider an MoE layer $\ell$ with $N_\ell$ experts $\{E_{\ell,i}\}_{i=1}^{N_\ell}$ and a Top-$K$ router. For an input hidden state $\bm h$, the router computes logits $\bm W_\ell\bm h$ and selects experts through $I_{\ell,i}(\bm h)=\ind\!\left[i\in\operatorname{TopK}(\bm W_\ell\bm h)\right]$. Given an indicator vector $\bm I$ with $K$ active entries, the gate coefficients and layer output are
\begin{equation*}
 \alpha_{\ell,i}(\bm h;\bm I)
 =\frac{I_i\exp[(\bm W_\ell\bm h)_i]}{\sum_{j}I_j\exp[(\bm W_\ell\bm h)_j]},
 \qquad
 \mathcal M_\ell(\bm h;\bm I)
 =\sum_{i=1}^{N_\ell}\alpha_{\ell,i}(\bm h;\bm I)\,E_{\ell,i}(\bm h)
\end{equation*}
(for full-expert softmax routers, the denominator is $\sum_j\exp[(\bm W_\ell\bm h)_j]$ and the same decomposition applies). Holding layer $\ell$ itself unquantized, upstream quantization perturbs its input hidden state from $\bm h_\ell$ to $\hat{\bm h}_\ell$, changing the output from $\bm y_\ell=\mathcal M_\ell\big(\bm h_\ell;\bm I_\ell(\bm h_\ell)\big)$ to $\hat{\bm y}_\ell=\mathcal M_\ell\big(\hat{\bm h}_\ell;\bm I_\ell(\hat{\bm h}_\ell)\big)$. Freezing expert selections to the original mask $\bm I_\ell(\bm h_\ell)$ as in Section~\ref{sec:motivation} and inserting that fixed-route output as an intermediate term splits the upstream-induced change exactly:
\begin{equation}
\begin{aligned}
 \hat{\bm y}_\ell-\bm y_\ell
 &=\underbrace{\mathcal M_\ell\big(\hat{\bm h}_\ell;\bm I_\ell(\bm h_\ell)\big)
 -\mathcal M_\ell\big(\bm h_\ell;\bm I_\ell(\bm h_\ell)\big)}_{\text{fixed-route effect}}\\[2pt]
 &\quad+\underbrace{\mathcal M_\ell\big(\hat{\bm h}_\ell;\bm I_\ell(\hat{\bm h}_\ell)\big)
 -\mathcal M_\ell\big(\hat{\bm h}_\ell;\bm I_\ell(\bm h_\ell)\big)}_{\text{routing-induced effect}}.
\end{aligned}
\label{eq:fix-op}
\end{equation}
Applying this selection freezing at every layer defines the fixed-route model of Eq.~\eqref{eq:H}.

\paragraph{Interaction orders.}
The aggregate interactions in Eq.~\eqref{eq:four-term} admit anchored expansions:
\begin{equation*}
 I_H(S)=\sum_{\substack{i<j\\ i,j\in S}}H_{ij}+\sum_{\substack{i<j<k\\ i,j,k\in S}}H_{ijk}+\cdots,
 \qquad
 I_R(S)=\sum_{\substack{i<j\\ i,j\in S}}R_{ij}+\sum_{\substack{i<j<k\\ i,j,k\in S}}R_{ijk}+\cdots,
\end{equation*}
where, for example, $H_{ij}=H(\{i,j\})-H(i)-H(j)$ and $R_{ij}=R(\{i,j\})-R(i)-R(j)$, and higher-order terms are defined by inclusion--exclusion. The expansions are exact and include every order up to $|S|$.

\section{Fisher Approximation of Fixed-Route Distortion}
\label{app:fisher}

The single-expert fixed-route distortion is
\begin{equation*}
 H_i(b)=\E_x\E_{y\sim p_0(\cdot\mid x)}\!\left[\log p_0(y\mid x)-\log p^{\fix}_{i,b}(y\mid x)\right].
\end{equation*}
Expanding $\log p^{\fix}_{i,b}$ to second order around the original weights, where the fixed-route model coincides with $p_0$, gives
\begin{equation*}
 H_i(b)\approx-\E_x\E_{p_0}\!\left[\nabla_{\bm\theta_i}\log p_0\right]^{\!\top}\!\Delta\bm\theta_i(b)
 -\tfrac12\,\Delta\bm\theta_i(b)^{\top}\,\E_x\E_{p_0}\!\left[\nabla^2_{\bm\theta_i}\log p_0\right]\Delta\bm\theta_i(b),
\end{equation*}
where derivatives are taken through the fixed-route model. Normalization of $p_0$ implies $\E_{y\sim p_0}[\nabla_{\bm\theta_i}\log p_0(y\mid x)]=0$, so the first-order term vanishes. Under standard regularity conditions, the information-matrix identity gives $-\E_{p_0}[\nabla^2\log p_0]=\E_{p_0}[\nabla\log p_0\nabla\log p_0^\top]$, which yields Eq.~\eqref{eq:fisher-H}.

\subsection{Unbiasedness of the Projected Fisher Score}
\label{app:unbiased}

Fix the contexts and original selections, and write $a_{s,t}=\nabla_{\bm\theta_i}\log p^{\fix}_{\bm\theta_0}(y_{s,t}\mid x_{s,<t})^\top\Delta\bm\theta_i(b)$. Then
\begin{equation*}
 \big(\widetilde{\bm g}_{g,i}^\top\Delta\bm\theta_i(b)\big)^2
 =\frac1B\sum_{s,s'\in\mathcal G_g}\frac{1}{\sqrt{T_sT_{s'}}}\sum_{t=1}^{T_s}\sum_{t'=1}^{T_{s'}}a_{s,t}\,a_{s',t'}.
\end{equation*}
Since the fixed-route model equals $p_0$ at $\bm\theta_0$ and $y_{s,t}\sim p_0(\cdot\mid x_{s,<t})$, each $a_{s,t}$ has zero mean. Labels at different positions are sampled independently while the prefixes are held fixed, so $\E[a_{s,t}a_{s',t'}]=0$ whenever $(s,t)\neq(s',t')$. Therefore
\begin{equation*}
 \E\!\left[\widetilde H_i(b)\right]
 =\frac{1}{2GB}\sum_{g=1}^G\sum_{s\in\mathcal G_g}\frac{1}{T_s}\sum_{t=1}^{T_s}\E\!\left[a_{s,t}^2\right]
 =\frac12\,\Delta\bm\theta_i(b)^\top\bar{\bm F}_{ii}\,\Delta\bm\theta_i(b),
\end{equation*}
where $\bar{\bm F}_{ii}$ is the calibration-set Fisher block, equally weighted per sequence and per token.

\subsection{Local Quadratic Proposal for Joint Refinement}
\label{app:refinement}

At refinement iteration $t$ with current allocation $\bm b^{(t)}$ and quantized weights $\bm\theta^{(t)}$, changing expert $i$ by $\pm k$ bits ($1\le k\le k_{\max}$, restricted to $\calB$) perturbs its weights by $\Delta\bm\theta_i^{\pm k}=Q_{b_i^{(t)}\pm k}(\bm\theta_{0,i})-Q_{b_i^{(t)}}(\bm\theta_{0,i})$. Under the current expert selections, we approximate each single-expert change by a local quadratic:
\begin{equation*}
 \widehat{\Delta D}_i^{\pm k}=\big(\bm g_i^{(t)}\big)^{\!\top}\Delta\bm\theta_i^{\pm k}+\tfrac12\big(\Delta\bm\theta_i^{\pm k}\big)^{\!\top}\bm F_{ii}^{(t)}\Delta\bm\theta_i^{\pm k},
 \qquad
 \bm g_i^{(t)}=\nabla_{\bm\theta_i}D(\bm\theta)\big|_{\bm\theta=\bm\theta^{(t)}},
\end{equation*}
where $\bm F_{ii}^{(t)}$ is the Fisher block at $\bm\theta^{(t)}$ and the first-order term generally does not vanish away from $\bm\theta_0$. Using $P$ shared projected-gradient probes $\bm r^{(t)}_{s,i}$, we write $u^{(k)}_{s,i}=(\bm r^{(t)}_{s,i})^\top\Delta\bm\theta_i^{+k}$ and $d^{(k)}_{s,j}=(\bm r^{(t)}_{s,j})^\top\Delta\bm\theta_j^{-k}$, so that the quadratic terms evaluate as $\|\bm u_i^{(k)}\|^2/(2P)$ and $\|\bm d_j^{(k)}\|^2/(2P)$ without forming Fisher matrices. For each $k$, we shortlist the $m$ increases and $m$ decreases with the smallest predicted distortion changes, pair distinct experts $(i,j)$ with local cross-term
\begin{equation*}
 \widehat{\Delta D}_{i,j}^{(k)}=\widehat{\Delta D}_i^{+k}+\widehat{\Delta D}_j^{-k}+\tfrac1P\big(\bm u_i^{(k)}\big)^{\!\top}\bm d_j^{(k)},
\end{equation*}
merge and deduplicate across $k\in\{1,\dots,k_{\max}\}$, and evaluate the $q$ best-scoring candidates in parallel under exact standard-routing KL $D$. All experiments use $k_{\max}=4$, $m=64$, and $q=32$.

\section{Experimental Details}
\label{app:details}

\paragraph{Analysis protocol.}
The analysis of Sections~\ref{sec:motivation} and~\ref{sec:analysis} quantizes the gate, up, and down projections of routed experts with row-wise asymmetric RTN, grouped along the input channels. OLMoE-1B-7B-0125-Instruct ($64$ experts, top-$8$), Qwen3-30B-A3B ($128$, top-$8$) and Qwen3.5-35B-A3B ($256$, top-$8$) use INT4 with group size $128$ and FP16 activations; GPT-OSS-20B ($32$, top-$4$) runs in BF16 with natively MXFP4 experts, so we take the dequantized MXFP4 weights as the reference model and quantize at INT2 with group size $16$. Distortions are token-level full-vocabulary KL divergences accumulated in FP64 over $256$ model-generated responses, averaged within a response and then with equal weight across responses. We measure every single expert ($1{,}024$, $6{,}144$, $10{,}240$, and $768$ respectively) and $100$ joint configurations, each quantizing half of the experts, with configurations and contexts frozen across all measurements. Each run verifies bitwise agreement of a routing-frozen no-op pass, a suffix replay, and weight restoration.

The dense counterparts in Figure~\ref{fig:rank-similarity}(a) follow the same protocol with one layer's complete MLP as the quantization unit: Qwen3-1.7B ($28$ layers), Llama-3.1-8B-Instruct ($32$) and Qwen3-32B ($64$) in FP16 at INT4 with group size $128$, each scored on its own $256$ greedily generated responses, every single layer measured plus $100$ random configurations quantizing half of the layers. Dense models have no routing, so $H$ and $D$ coincide and only $D$ is reported. For allocation budgets in Eq.~\eqref{eq:budget}, we use nominal bit widths $c(b)=b\in\{0,1,2,3,4\}$ so that $\pm k$-bit transfers preserve the average budget exactly; for actual storage under group size $128$, FP16 group scales and zero points add $0.25$ effective bits per non-pruned weight, which is included in the model residency numbers of Table~\ref{tab:runtime}.

\paragraph{Evaluation and scoring.}
All methods and reference models use the same scoring rule: we extract the last complete \texttt{\textbackslash boxed} or \texttt{\textbackslash fbox} answer from the reasoning content followed by the response, and apply a math verifier. If no complete box exists, the original grade is retained; an empty complete box is graded incorrect. This rule also accepts boxed answers in unfinished reasoning.

\paragraph{Serving setup.}
We compare FP16, FP8 W8A8, uniform expert W4A16, and mixed-precision expert quantization with a nominal average of 2 bits, using group-128 RTN for the mixed configuration. All configurations run sequentially on the same NVIDIA H100 80\,GB GPU with vLLM 0.8.5 and tensor parallelism 1. Each repetition submits a cohort of $60$ requests, each with $8{,}192$ input tokens and exactly $2{,}048$ generated tokens, using identical WikiText prompts, greedy decoding, FP16 KV cache, matched scheduling and CUDA Graph settings, and prefix caching disabled. Each configuration receives the same $90\%$ device-memory budget with an additional 2\,GiB safety reserve; the remaining memory is assigned to the KV cache through native profiling. We run one warm-up cohort followed by five measured cohorts; model residency counts model tensors and quantization metadata, and the preemption counts were identical across all five. Throughput is total generated tokens divided by cohort completion time, reported as mean and sample standard deviation; latency percentiles pool the $300$ measured requests per configuration. Timing excludes model loading and HTTP transport.

\end{document}